**Amount of words: 7237**

# An Effective Energy Consumption Prediction Model in Robot-assisted Additive Manufacturing Using Physics-informed LSTM Neural Network

C. L. Li[a, b], Y.C. Jiao[a, b], K. Ren[c,d*], N. Liu[e**], and Y. F. Zhang[a,b]

a: Department of Mechanical Engineering, National University of Singapore, Republic of Singapore

b: National University of Singapore (Chongqing) Research Institute, PR China

c: State Key Laboratory of Fluid Power and Mechatronic Systems, School of Mechanical Engineering, Zhejiang University, PR China

d: Zhejiang Key Laboratory of Additive Manufacturing Technology and Equipment, School of Mechanical Engineering, Zhejiang University, PR China e: Advanced Remanufacturing & Technology Centre (ARTC), Agency for Science, Technology and Research (A*STAR), 3 CleanTech Loop, #01-01 CleanTech Two, Singapore 637143, Republic of Singapore

*Corresponding author: ren_kai@zju.edu.cn,

**Corresponding author: liu_ning@a-star.edu.sg

## Abstract

Robot-assisted additive manufacturing (AM) has been widely adopted in industrial applications, particularly for fabricating large-scale parts. This requires long-duration robotic operation and irregular motor motion, making energy consumption (EC) modeling particularly challenging. Existing robotic dynamics analysis and pure data-driven approaches fail to capture the nonlinear EC patterns under complex constraints, restricting further application in energy-efficient AM planning. This paper presents a novel hybrid robot EC modeling framework that combines robot physics model with long short-term memory (LSTM) networks. It enables accurate EC prediction for unseen deposition patterns in robot-assisted AM. The framework firstly computes joint-level motor currents from the robot physics model and then applies joint-specific current LSTM (C-LSTM) networks to compensate for residual errors. A separate EC LSTM model further maps the compensated currents to instantaneous power and total EC. Experimental validation on six representative deposition patterns showed that the proposed method reduces EC prediction error from 9.78% to 1.01% on fully unseen trajectories. More importantly, the framework supports pre-execution EC estimation for arbitrary deposition paths, enabling energy-efficient motion planning prior to actual printing. To the best of authors’ knowledge, this is the first trajectory-dependent EC modeling framework for robot-assisted AM, offering a physically interpretable yet generalizable solution for next-generation intelligent and sustainable manufacturing systems.

# List of nomenclatures

| | |
|---|---|
| EC | Energy consumption for the robot manipulator |
| C-LSTM | Joint-specific LSTM for compensating the prediction currents from robot physics model |
| $\boldsymbol{L}$ | A given deposition pattern |
| $n$ | Used robot manipulator degree of freedom |
| $s_t$ | Equally spaced waypoints sampled from deposition path in $\boldsymbol{L}$ |
| $\boldsymbol{\tau}(s_t)$ | The torque values of $n$ joints at waypoint $s_t$ |
| $\boldsymbol{K}$ | A joint-specific drive gain matrix between $\boldsymbol{\tau}(s_t)$ and the joint motor current |
| $\boldsymbol{\pi}$ | Dynamic parameter vector to be identified in the physics model |
| $\boldsymbol{\theta}(s_t)$ | The positionsof $n$ joints at waypoint $s_t$ |
| $\dot{\boldsymbol{\theta}}(s_t)$ | The velocities of $n$ joints at waypoint $s_t$ |
| $\ddot{\boldsymbol{\theta}}(s_t)$ | The accelerations of $n$ joints at waypoint $s_t$ |
| $w$ | A sliding window for model’s input sequence of normalized $\boldsymbol{\theta}(s_t)$, $\dot{\boldsymbol{\theta}}(s_t)$, and $\ddot{\boldsymbol{\theta}}(s_t)$ |
| $\boldsymbol{i}_{dyn}(s_t)$ | The predicted joint current of $n$ joints at $s_t$ by robotic physics model |
| $\boldsymbol{i}_{comp}(s_t)$ | Predicted joint currents at $s_t$ with LSTM compensation for all $n$ joints |
| $\boldsymbol{i}_{meas}(s_t)$ | Measured joint currents at $s_t$ for all $n$ joints |
| $\boldsymbol{i}_{pred}(s_t)$ | Predicted joint currents at $s_t$ for all $n$ joints by the proposed physics-informed LSTM model |
| $\boldsymbol{P}_{pred}(s_t)$ | Predicted robot instantaneous power at $s_t$ by a LSTM-based power prediction model |
| $\boldsymbol{P}_{real}(s_t)$ | Measured robot instantaneous power at $s_t$ |
| RMSE | Root mean squared error |
| NRMSE | Normalized RMSE |
| MAPE | Mean absolute percentage error |

# 1. Introduction

In recent years, energy consumption (EC) has become a critical concern in the manufacturing industry (Aduba et al., 2025). In the period 2022-2024, industry accounted for almost 50% of electricity demand growth (*Executive Summary – Electricity 2025 – Analysis*, n.d.), with robotic systems representing a growing portion of this trend (Gadaleta et al., 2019). The growing EC burden of robotic operations has placed mounting pressure on manufacturers to enhance EC efficiency for both cost reduction (P. Li et al., 2025) and sustainability compliance (Raileanu et al., 2017). For example, the robotic systems have been further integrated into additive manufacturing (AM), where consistent, high-precision trajectory execution is essential to maintain the deposition quality (Z. Wang, Li, et al., 2025). With the growing adoption of AM in large-scale and long-duration tasks that may require continuous robotic operation over several hours till days(C. Li et al., 2024), estimating and controlling robot EC has emerged as a key technical and environmental challenge.

The robot EC becomes particularly pronounced in robot-assisted AM scenarios, where energy efficiency must be considered during the early stages of process design (Ma et al., 2021). Unlike traditional point-to-point industrial tasks, AM processes require robots to execute complex and continuous trajectories over extended durations (K. Wang et al., 2022). Recent studies have identified motion planning as a critical factor influencing EC in robotic systems (W. Zhang et al., 2009). In a metal robot-assisted AM case(Saunders, 2019), a robot manipulator can consume energy between 42 and 86 kWh (Bekker et al., 2016). This level of EC makes the robot’s EC a non-negligible portion of the overall production cost (Gonçalves et al., 2023). In parallel, several robot energy-efficient scheduling methods have achieved up to 20% reductions in EC by optimizing robot timing and motion coordination (Kolíbal & Smetanová, 2010). In the reported robotics research work, there primarily includes two categories of the robot EC prediction approaches: neural-network-based and robot-dynamics-based approaches, each offering distinct benefits and drawbacks.

Neural-network-based models (**Fig 1** (a)) directly learn the mapping relationship between motion features and the EC. For instance, researchers predict EC from measured motor currents, often enhanced by deep learning architectures such as ResNet (Yao et al., 2022) and BN-LSTM (Lin et al., 2024) that incorporate joint states and motion types. Although these models achieve high prediction accuracy during execution (Yao et al., 2024), they cannot support energy-efficient design, as the motor currents are not accessible prior to the robot’s physical execution and cannot be obtained in advance through a simulation environment (Z. Wang, Li, et al., 2025). Therefore, they remain unsuitable for the proactive EC optimization required in AM (Z. Wang, Jiang, et al., 2025). Alternatively, joint positions, velocities, and accelerations were utilized as the input of models to predict power using architectures like LSTM, achieving promising accuracy under controlled trajectories (Jiang et al., 2023). However, the performance declines on unseen data, especially when the model is trained and validated on split portions of the same sequence (Z. Wang, Li, et al., 2025). In AM tasks where deposition paths vary frequently (C. Li et al., 2023), their performance on unseen patterns deteriorates without substantial retraining (Perani et al., 2023).

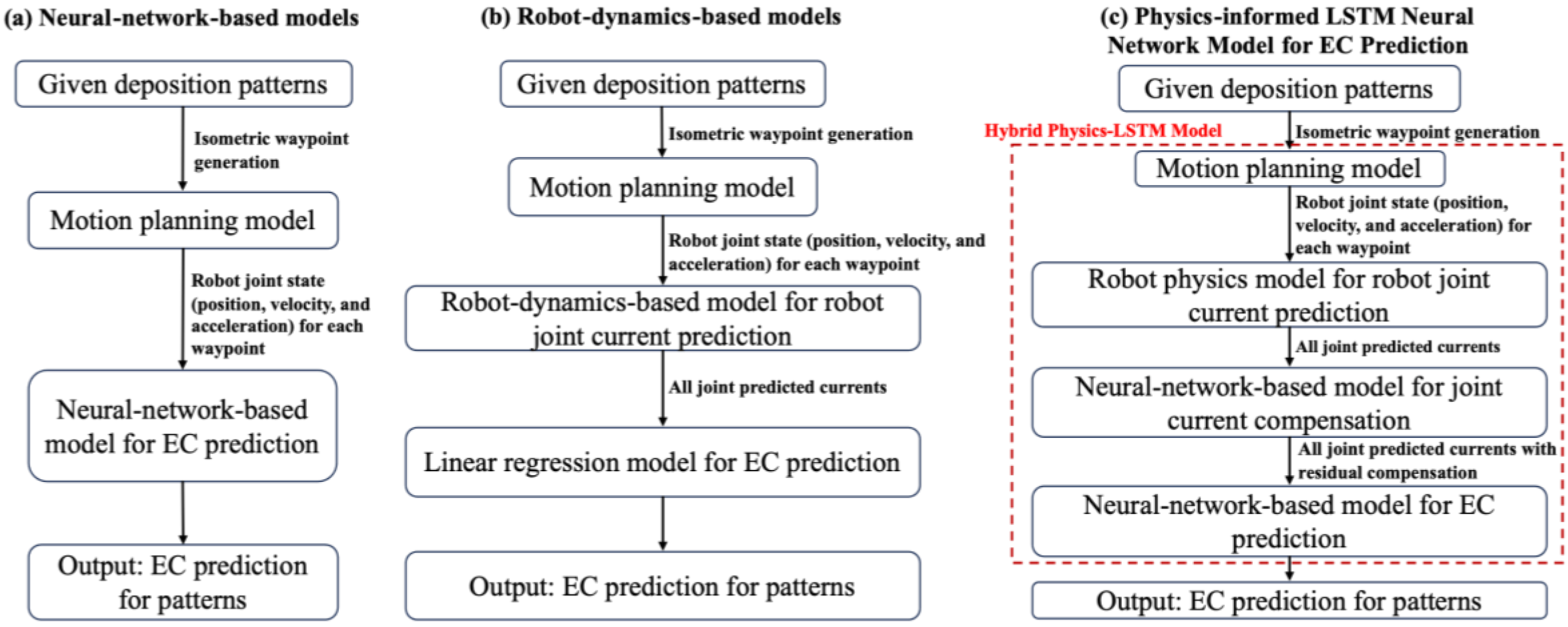

**Fig 1**. Architecture of the approaches for robot EC prediction

Robot-dynamics-based models (**Fig 1** (b)) predict EC from a physics-grounded perspective, obtaining joint torques or currents from dynamic equations. Foundational algorithms such as the recursive Newton–Euler method (Luh et al., 1980), articulated-body dynamics (Featherstone, 1983), and recursive Lagrangian formulation (Hollerbach, 1980) have been widely used for real-time torque estimation. Subsequent work extended these models through frequency-domain identification frameworks using band-limited excitation and weighted least squares, achieving high-precision joint torque prediction with industrial settings (Swevers et al., 2007). Further improvements incorporated joint elasticity, drive gain uncertainty, and unmodeled friction to better handle variable load conditions (Mamedov & Mikhel, 2020). Despite these advances, most robot-dynamics-based models remain confined to joint torque prediction. Their direct extension to EC still remains limited, especially under the quasi-static, discontinuous motor rotation which are typical in AM scenarios (Kasilingam et al., 2024). Even when power prediction models are built from dynamic parameters (Heredia et al., 2021), their accuracy often declines sharply when applied to realistic, constraint-driven AM trajectories.

To overcome these challenges, physics-informed neural networks (PINNs) have recently emerged as a promising approach. By embedding physical laws into learning architectures, these models retain generality while improving prediction accuracy. In principle, physics-informed models can bridge the gap between data-driven flexibility and physical consistency, making them attractive for EC modeling in robotic systems. However, most existing PINN studies focus on joint dynamics (Verstraten et al., 2016) or torque estimation (Yang et al., 2023), and few have addressed EC prediction in the context of robot-assisted AM, where the power usage is strongly influenced by task-specific motion constraints and intermittent movement patterns. Therefore, this paper proposes a physics-informed LSTM modeling framework for EC prediction (**Fig 1** (c)). The key contributions of this work are summarized as follows:

1) a two-stage physics-informed LSTM framework is proposed for pre-execution EC prediction in robot-assisted AM, enabling energy-efficient motion planning, providing guidance for future energy-efficient motion planning.
2) A joint-specific residual compensation network, C-LSTM, is developed to refine joint currents predicted by the robot’s physical model, effectively addressing quasi-static and constrained motions in robot-assisted AM.
3) A unified power model, EC LSTM, is proposed to map compensated joint currents to instantaneous and total robot EC across diverse AM trajectories.

4) The validation experiment achieves an 89.6% reduction in the EC prediction error compared with previous methods (Heredia et al., 2021) on unseen test deposition patterns, demonstrating strong generalization and robustness over existing approaches.

The remainder of this paper is organized as follows: Section 2 presents the physics-informed LSTM modeling framework, covering robot dynamics, theoretical analysis of the neural network, and its structural design. Section 3 describes the experimental setup, deposition pattern design, and data collection process, and reports quantitative results on joint current compensation, power prediction, and total EC estimation, followed by an in-depth discussion. Finally, Section 4 concludes the paper and outlines directions for future research in real-time optimization and robot-assisted AM integration.

# 2. Methodology

This section presents the methodology of the proposed physics-informed LSTM modeling framework. Section 2.1 introduces the modeling process for current prediction, combining physics-based modeling with data-driven residual learning. Section 2.2 describes how the compensated current is mapped to instantaneous power and total EC using an EC LSTM predictor. Finally, Section 2.2.2 evaluates the prediction accuracy and generalization using standard metrics.

## 2.1 Physics-informed LSTM modeling for current prediction

### 2.1.1 Physics model of robot manipulators

For a given deposition pattern $\boldsymbol{L}$, the path is interpolated into equally spaced waypoints $s_t(t = 1,2,\ldots,m)$, denoted as the set $\boldsymbol{S}$, to comply with the motion requirements of the robot manipulator. The physics model of an $n$-degree-of-freedom ($n$-DOF) robot manipulator are described by the Lagrangian equation of motion in Eq. (1) (“Robot Modeling and Control, Second Edition [Bookshelf],” 2022), relating joint $\boldsymbol{\tau}(s_t)$ to joint states ($\boldsymbol{\theta}(s_t)$, $\dot{\boldsymbol{\theta}}(s_t)$, $\ddot{\boldsymbol{\theta}}(s_t)$). The $n \times 1$ vectors $\boldsymbol{\tau}(s_t)$, $\boldsymbol{\theta}(s_t)$, $\dot{\boldsymbol{\theta}}(s_t)$, and $\ddot{\boldsymbol{\theta}}(s_t)$ denote joint torque, positions, velocities, and accelerations, respectively. As shown in Eq. (2) (Wu et al., 2010), the Eq. (1) can be linearly parameterized with respect to a $n_{\pi} \times 1$ dynamic parameter vector $\boldsymbol{\pi}(s_t)$ and a $n \times n_{\pi}$ regressor matrix $\boldsymbol{Y}\left(\boldsymbol{\theta}(s_t), \dot{\boldsymbol{\theta}}(s_t), \ddot{\boldsymbol{\theta}}(s_t)\right)$ (Sciavicco & Siciliano, 2012). The vector $\boldsymbol{\pi}$ includes parameters of inertial parameters of each link, actuator parameters, and friction parameters. While kinematic parameters are typically been provided by manufacturers, dynamic parameters are often unavailable (Gautier & Khalil, 1990). The relationship between $\boldsymbol{\tau}(s_t)$ and the joint motor current is typically modeled by a joint-specific drive gain matrix $\boldsymbol{K}$ (Wensing et al., 2017). Based on this relationship, the $n \times 1$ vector $\boldsymbol{i}_{dyn}(s_t)$ for predicted joint current can be calculated from the $\boldsymbol{\tau}$ as shown in Eq. (3). The $\boldsymbol{K}$ is identified offline based on current–torque calibration tests (Mamedov & Mikhel, 2020). The dynamic parameters $\boldsymbol{\pi}$, defined as Eq. (4), are identified through dynamic identification experiments using persistently exciting trajectories (S. Wang et al., 2024).

$$\boldsymbol{M}\big(\boldsymbol{\theta}(s_t)\big)\ddot{\boldsymbol{\theta}}(s_t) + \boldsymbol{C}\big(\boldsymbol{\theta}(s_t), \dot{\boldsymbol{\theta}}(s_t)\big)\dot{\boldsymbol{\theta}}(s_t) + \boldsymbol{F}\big(\dot{\boldsymbol{\theta}}(s_t)\big) + \boldsymbol{g}\big(\boldsymbol{\theta}(s_t)\big) = \boldsymbol{\tau}(s_t) \tag{1}$$

$\boldsymbol{M}\big(\boldsymbol{\theta}(s_t)\big)$ is an $n \times n$ inertia matrix. $\boldsymbol{C}\left(\boldsymbol{\theta}(s_t), \dot{\boldsymbol{\theta}}(s_t)\right)$ denotes the $n \times n$ Coriolis and centrifugal forces matrix. $\boldsymbol{F}\left(\dot{\boldsymbol{\theta}}(s_t)\right)$, $\boldsymbol{g}\big(\boldsymbol{\theta}(s_t)\big)$, and $\boldsymbol{\tau}(s_t)$ denote $n \times 1$ torque vectors of friction, gravity, and joint actuation, respectively.

$$\boldsymbol{Y}\left(\boldsymbol{\theta}(s_t), \dot{\boldsymbol{\theta}}(s_t), \ddot{\boldsymbol{\theta}}(s_t)\right)\boldsymbol{\pi} = \boldsymbol{\tau}(s_t) \tag{2}$$

$$\boldsymbol{i}_{dyn}(s_t) = \boldsymbol{K}^{-1}\boldsymbol{\tau}(s_t) = \boldsymbol{K}^{-1}\boldsymbol{Y}(s_t)\left(\boldsymbol{\theta}(s_t), \dot{\boldsymbol{\theta}}(s_t), \ddot{\boldsymbol{\theta}}(s_t)\right)\boldsymbol{\pi}(s_t) \tag{3}$$

$$\boldsymbol{\pi} = [\boldsymbol{I}_{xx}\ \boldsymbol{I}_{xy}\ \boldsymbol{I}_{xz}\ \boldsymbol{I}_{yy}\ \boldsymbol{I}_{yz}\ \boldsymbol{I}_{zz}\ \boldsymbol{H}_x^T\ \boldsymbol{H}_y^T\ \boldsymbol{H}_z^T\ \boldsymbol{m}\ \boldsymbol{J}\ \boldsymbol{f}_v\ \boldsymbol{f}_c\ \boldsymbol{f}_o] \tag{4}$$

Where $\boldsymbol{I}_{xx}$, $\boldsymbol{I}_{xy}$, $\boldsymbol{I}_{xz}$, $\boldsymbol{I}_{yy}$, $\boldsymbol{I}_{yz}$, and $\boldsymbol{I}_{zz}$ are inertia tensors of robot $n$ links, respectively. $\boldsymbol{H}_x^T$, $\boldsymbol{H}_y^T$, and $\boldsymbol{H}_z^T$ are the first-order mass moments of $n$ links. $\boldsymbol{m}$ and $\boldsymbol{J}$ are mass and rotor inertia of $n$ links, respectively. $\boldsymbol{f}_v$, $\boldsymbol{f}_c$, and $\boldsymbol{f}_o$ are the coefficient of the Coloumb friction, the coefficient of the viscous friction, and an offset due to motor current offset, respectively (Gautier & Briot, 2013).

### 2.1.2 Residual compensation model C-LSTM for joint current

To address the accuracy drop of $\boldsymbol{i}_{dyn}(s_t)$ under constraint-driven deposition patterns $\boldsymbol{L}$, the C-LSTM network learns the residual discrepancy between $\boldsymbol{i}_{dyn}(s_t)$ and actual measured currents $\boldsymbol{i}_{meas}(s_t)$. Specifically, the model’s input is the sequence of normalized $\boldsymbol{\theta}(s_t)$, $\dot{\boldsymbol{\theta}}(s_t)$, and $\ddot{\boldsymbol{\theta}}(s_t)$ over a sliding window of length $w$, as defined in Eqs. (5) and (6), and outputs a compensation term $\boldsymbol{i}_{comp}(s_t)$ (Eq. 7). Due to the motor’s inherent electrical time constant, current responses lag behind motion commands and are dynamically coupled with joint states (T. Zhang et al., 2023). To capture the temporal dependency of motor current, we employ an LSTM network. The input of the C-LSTM is a time sequence of joint $\boldsymbol{\theta}$, $\dot{\boldsymbol{\theta}}$, and $\ddot{\boldsymbol{\theta}}$ collected over the sliding window, serving as multi-modal input features. This structure effectively models the physics coupling between current and motion states. The network consists of two stacked LSTM layers two dropout layers, and a fully connected layer that maps the temporal features to a scalar (**Fig 2**). This correction accounts for systematic model errors, such as unmodeled friction or actuation delays. The final current prediction $\boldsymbol{i}_{pred}(s_t)$ is obtained by adding this learned residual to the physics model output (Eq. 9), while the training loss is computed as the mean squared error (MSE) between the $\boldsymbol{i}_{meas}(s_t)$ and $\boldsymbol{i}_{dyn}(s_t)$ (Eq. 8). Over time, the C-LSTM captures temporal trends in the residuals and improves the fidelity of current estimation.

$$f_{Norm}\left(\boldsymbol{\theta}(s_t)\right) = \frac{\boldsymbol{\theta}(s_t) - \boldsymbol{\mu}_{\boldsymbol{\theta}(s_t)}}{\boldsymbol{\sigma}_{\boldsymbol{\theta}(s_t)}} \tag{5}$$

where $\boldsymbol{\mu}_{\boldsymbol{\theta}(s_t)}$ and $\boldsymbol{\sigma}_{\boldsymbol{\theta}(s_t)}$ denote the mean and standard deviation of the variable over $\boldsymbol{\theta}(s_t)$.

$$\boldsymbol{X}_N(s_t) = \begin{bmatrix} f_{Norm}\left(\boldsymbol{\theta}(s_{t-w+1})\right) & f_{Norm}\left(\dot{\boldsymbol{\theta}}(s_{t-w+1})\right) & f_{Norm}\left(\ddot{\boldsymbol{\theta}}(s_{t-w+1})\right) \\ f_{Norm}\left(\boldsymbol{\theta}(s_{t-w+2})\right) & f_{Norm}\left(\dot{\boldsymbol{\theta}}(s_{t-w+2})\right) & f_{Norm}\left(\ddot{\boldsymbol{\theta}}(s_{t-w+2})\right) \\ \vdots & \vdots & \vdots \\ f_{Norm}\left(\boldsymbol{\theta}(s_t)\right) & f_{Norm}\left(\dot{\boldsymbol{\theta}}(s_{t-w+2})\right) & f_{Norm}\left(\ddot{\boldsymbol{\theta}}(s_{t-w+2})\right) \end{bmatrix} \tag{6}$$

$$\boldsymbol{i}_{comp}(s_t) = f_{LSTM1}(\boldsymbol{X}_N(s_t)) \tag{7}$$

$$Loss_1 = \frac{1}{m}\sum_{t=1}^{m}\left(\boldsymbol{i}_{meas}(s_t) - \boldsymbol{i}_{dyn}(s_t)\right)^2 \tag{8}$$

$$\boldsymbol{i}_{pred}(s_t) = \boldsymbol{i}_{dyn}(s_t) + \boldsymbol{i}_{comp}(s_t) \tag{9}$$

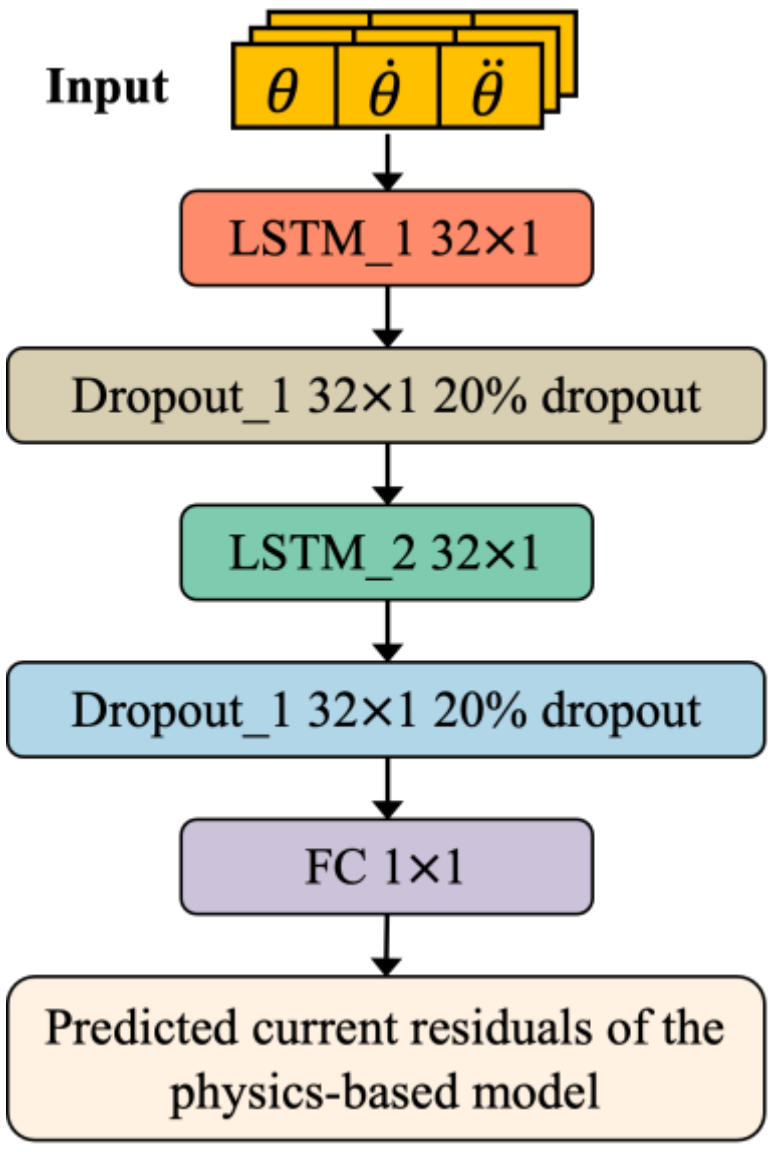

**Fig 2**. Architecture of the joint current compensation model, C-LSTM.

## 2.2 Power and EC prediction using EC LSTM

### 2.2.1 EC LSTM power prediction model

The EC LSTM power prediction network uses the $\boldsymbol{i}_{comp}(s_t)$ to predict the robot’s instantaneous electrical power $\boldsymbol{P}_{pred}(s_t)$. The relationship between the measured power $\boldsymbol{P}_{real}(s_t)$ and $\boldsymbol{i}_{comp}(s_t)$ is inherently non-linear, rather than a simple multiplication of constant voltage and current (Torayev et al., 2024). The value of $\boldsymbol{P}_{pred}(s_t)$ is calculated by adding the consumption of all manipulator sub-systems, as defined in Eq. (10) (Heredia et al., 2021). The input is the sequence of normalized $\boldsymbol{i}_{comp}(s_t)$ over a sliding window of length $w'$, as defined in Eqs. (11), and the output is a compensation term $\boldsymbol{P}_{pred}(s_t)$ (Eq. 12). $f_{LSTM2}$ is a nonlinear function learned by an LSTM network. It enables the model to capture inter-axis couplings and time delays occurred during simultaneously motors operation and regenerative breaking. The specific LSTM network structure consists of a BiLSTM layer followed by two fully connected layers with dropout and ReLU activation, mapping joint motion sequences to a scalar power output, as shown in **Fig 3**. Its training loss is computed as the MSE between the $\boldsymbol{P}_{real}(s_t)$ and $\boldsymbol{P}_{pred}(s_t)$ (Eq. 13).

Notably, in the lab built AM setting, the end-effector (deposition head) must maintain a fixed posture during deposition to ensure print quality. As a result, the last joint remains nearly static throughout the process, producing minimal motor current. Given its low and stable EC, the average current value $i_n$ from the training set, rather than a separate LSTM model, is utilized to estimate its power across all printing tasks. This simplification is both physically justified and empirically robust in the presented work.

Finally, **Fig 4** illustrates the complete framework for EC prediction in robot-assisted AM. The total EC over a printing pattern is computed by integrating the predicted instantaneous power along time. Specifically, at each waypoint $s_t$, the $\boldsymbol{P}_{pred}(s_t)$ is multiplied by the time difference $t_{s_t} - t_{s_{t-1}}$ from the previous waypoint $s_{t-1}$. The total EC is obtained by summing these products over the entire path, as defined in Eq. (14):

$$\boldsymbol{P}_{pred}(s_t) = \boldsymbol{P}_e(s_t) + \boldsymbol{P}_b(s_t) + \boldsymbol{P}_r(s_t) + \sum_{i=1}^{n} (\boldsymbol{P}_{m_i}(s_t) + \boldsymbol{P}_{md_i}(s_t)) \tag{10}$$

Where $\boldsymbol{P}_e(s_t)$, $\boldsymbol{P}_b(s_t)$, $\boldsymbol{P}_r(s_t)$, $(\boldsymbol{P}_{m_i}(s_t)$, and $\boldsymbol{P}_{md_i}(s_t)$ represent the electrical power consumed by the electronics, brakes, chopper resistance, each motor, and each motor driver, respectively.

$$\boldsymbol{I}_N(s_t) = \begin{bmatrix} f_{Norm}\left(i_1(s_{t-w'+1})\right) & \cdots & f_{Norm}\left(i_{n-1}(s_{t-w'+1})\right) & i_n \\ f_{Norm}\left(i_1(s_{t-w'+2})\right) & \vdots & f_{Norm}\left(i_{n-1}(s_{t-w'+2})\right) & i_n \\ \vdots & & \vdots & \vdots \\ f_{Norm}\left(i_1(s_t)\right) & \cdots & f_{Norm}\left(i_{n-1}(s_t)\right) & i_n \end{bmatrix} \tag{11}$$

$$\boldsymbol{P}_{pred}(s_t) = f_{LSTM2}\left(\boldsymbol{I}_N(s_t)\right) \tag{12}$$

$$Loss_2 = \frac{1}{m}\sum_{t=1}^{m}\left(\boldsymbol{P}_{real}(s_t) - \boldsymbol{P}_{pred}(s_t)\right)^2 \tag{13}$$

$$EC = \sum_{s_t=2}^{m} \boldsymbol{P}_{pred}(s_t) \cdot \left(t_{s_t} - t_{s_{t-1}}\right) \tag{14}$$

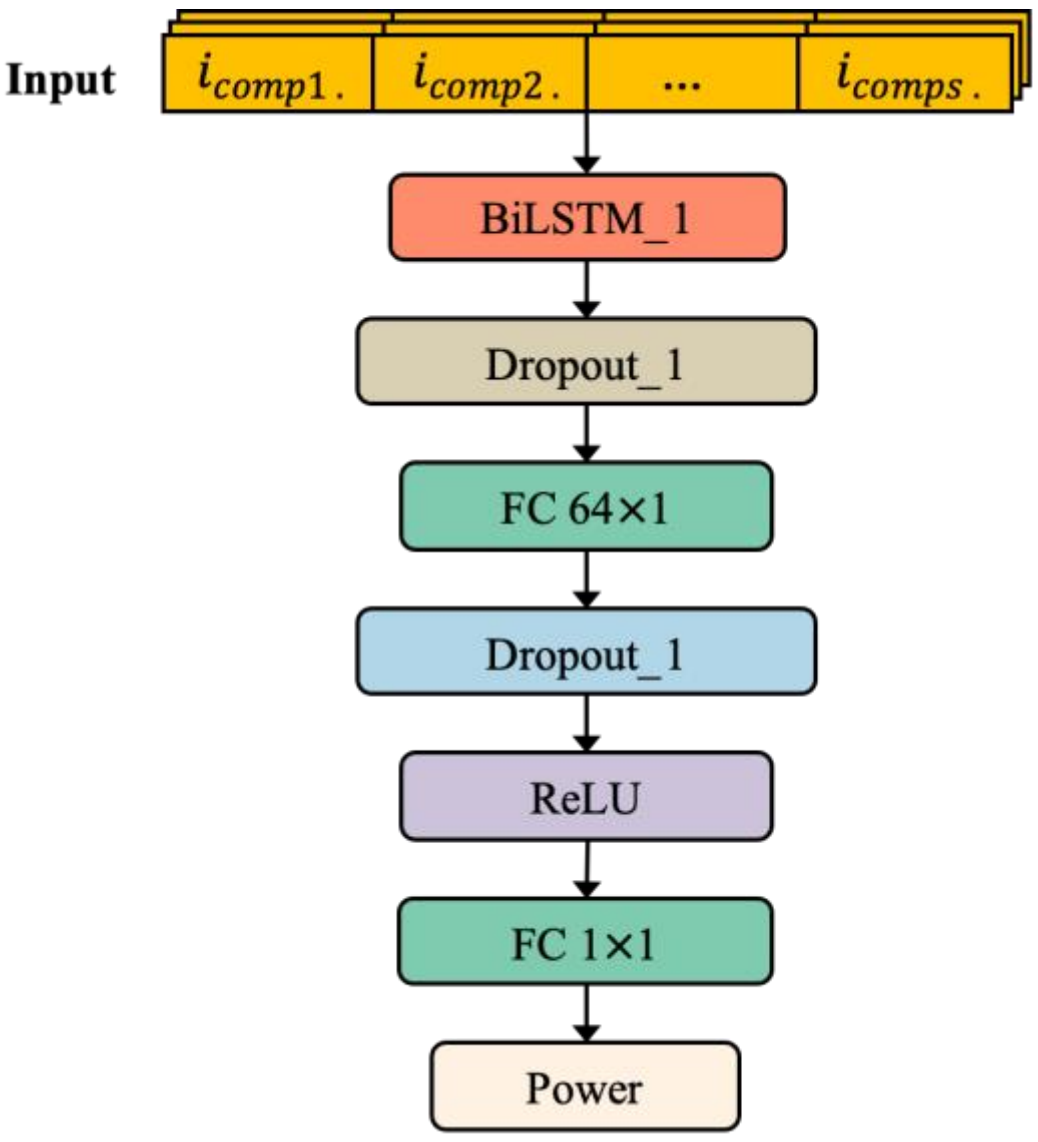

**Fig 3**. Architecture of the power prediction model, EC LSTM.

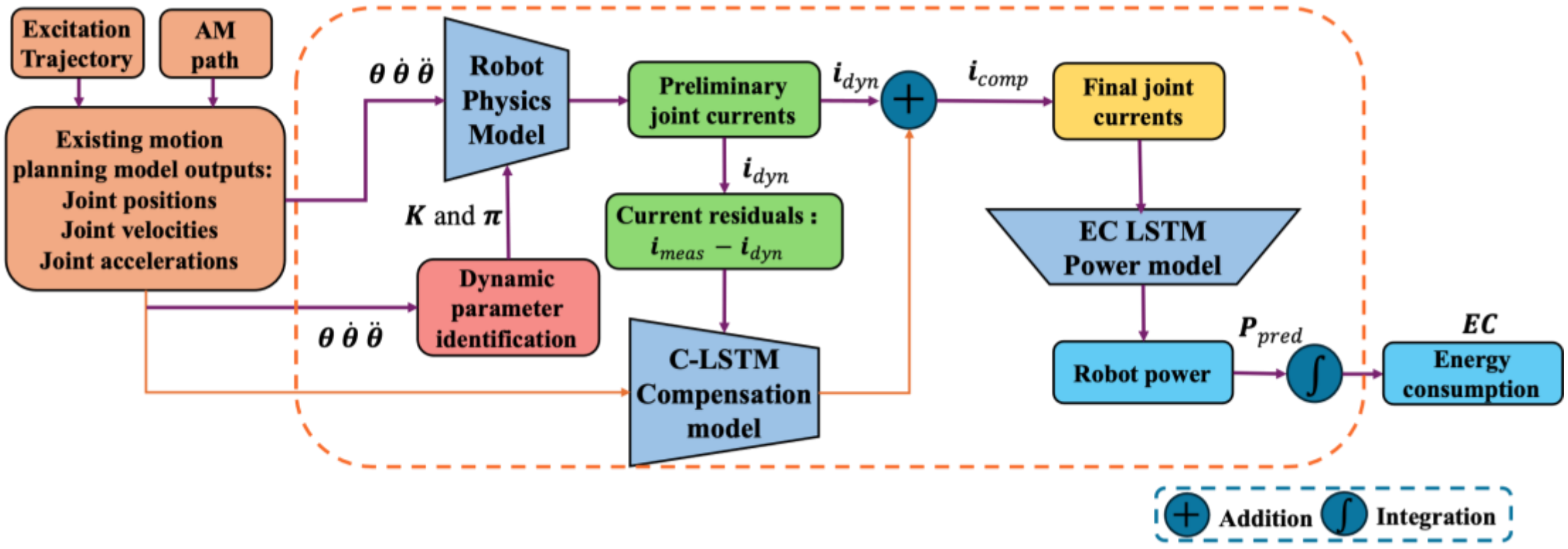

**Fig 4**. Architecture of physics-informed LSTM model for robot EC prediction

### 2.2.2 Model evaluation

To evaluate the accuracy of the current prediction and compensation, as well as the EC prediction, we compare the $\boldsymbol{i}_{dyn}(s_t)$, $\boldsymbol{i}_{comp}(s_t)$, $\boldsymbol{P}_{pred}(s_t)$, and EC with the ground truth of $\boldsymbol{i}_{meas}(s_t)$ , $\boldsymbol{P}_{real}(s_t)$ and measured EC using standard error metrics, including root mean squared error (RMSE), normalized

RMSE (NRMSE), and mean absolute percentage error (MAPE), as defined in Eqs. (15) – (17). Throughout the equation, $\boldsymbol{y}_{real}$ represents the ground-truth measurements (e.g., $\boldsymbol{i}_{meas}(s_t)$ and $\boldsymbol{P}_{real}(s_t)$ and $\boldsymbol{y}_{pre}$ denotes the values predicted by the proposed models (e.g., $\boldsymbol{i}_{dyn}(s_t)$, $\boldsymbol{i}_{comp}(s_t)$ and $\boldsymbol{P}_{pred}(s_t)$.

$$RMSE = \sqrt{\frac{\sum_{1}^{n}\left(\boldsymbol{y}_{real} - \boldsymbol{y}_{pre}\right)^2}{n}} \tag{15}$$

$$NRMSE = \frac{RMSE}{max(\boldsymbol{y}_{real}) - min(\boldsymbol{y}_{real})} \times 100\% \tag{16}$$

$$MAPE = \frac{1}{n}\sum_{1}^{n}\left|\frac{\boldsymbol{y}_{real} - \boldsymbol{y}_{pre}}{\boldsymbol{y}_{real}}\right| \times 100\% \tag{17}$$

# 3. Experiments

In this section, we conduct two stages of experiments to evaluate the effectiveness of the proposed physics-informed LSTM modeling framework. The first stage performs joint-level current compensation on four representative AM patterns for training and two additional patterns for testing. The second stage focuses on predicting the power and total EC of the robot manipulator using the testing deposition patterns. The physics-informed LSTM model is further benchmarked against existing approaches. The remainder of this section is organized as follows: Section 3.1 presents experimental setup and data collection; Section 3.2 presents the current compensation performance of the C- LSTM networks; Section 3.3 evaluates the EC LSTM power prediction results and compares different existing method; Section 3.4 discusses the accuracy of total EC estimation.

## 3.1 Experimental setup and data collection

The experiment was conducted on a 6-DoF ($n = 6$) robot manipulator system (Universal Robot 10 with a maximum payload capacity of 10 kg) to collect data and validate the proposed methodologies. The physical setup is shown in **Fig 5**. During physically running, joint-level data including joint $\boldsymbol{\theta}_{real}$, $\dot{\boldsymbol{\theta}}_{real}$, and $\boldsymbol{i}_{meas}$ were acquired via the robot's internal Real-Time Data Exchange (RTDE) protocol, which enables real-time communication between the robot controller and host computer. The $\ddot{\boldsymbol{\theta}}_{real}$ was determined by differentiating the $\dot{\boldsymbol{\theta}}_{real}$ with respect to time, i.e., $\ddot{\boldsymbol{\theta}}_{real} = \Delta\dot{\boldsymbol{\theta}}_{real}/\Delta t$, and subsequently filtered using a low-pass filter to suppress high-frequency noise. Based on the tutorials from Universal Robot (*Real-Time Data Exchange (RTDE) Guide — PolyScope Tutorials Documentation*, n.d.), masterboard voltage $V_m$ and current $I_m$ were also recorded for subsequent power ($\boldsymbol{P}_{real}(s_t) = I_m(s_t) \times V_m(s_t)$) and EC computation.

To identify physics model parameter $\boldsymbol{K}$ and $\boldsymbol{\pi}$, two excitation trajectories were generated. Both sets activated all six joints with sufficient excitation while ensuring collision-free operation within the limited workspace, including surrounding boundaries and installed hardware. Firstly, a 1.77 kg deposition head was mounted on the end flange plate to capture its mass and dynamic influence. After that, the second excitation trajectory was executed under unloaded conditions, with the deposition head removed. This dataset was used to identify the drive gains $\boldsymbol{K}$. The Physically Consistent OLS (PC-OLS) method (Mamedov & Mikhel, 2020) and QR decomposition method (Wu et al., 2010) were used to identify $\boldsymbol{K}$ and $\boldsymbol{\pi}$. The results are presented in **Appendix A**. Due to limited space, the main outputs of UR robot controller (*Real-Time Data Exchange (RTDE) Guide - 22229*, n.d.) are listed in **Appendix B**, with all trajectory data for both loaded and unloaded conditions collected and processed into CSV format.

To collect AM-specific data for proposed model training and validation, six representative deposition patterns were designed to simulate typical motions in robot-assisted AM. Specifically, four patterns were selected for training (**Fig 6**), while the remaining two were used to test the trained model (**Fig 7**). The data for all deposition patterns were collected on different days instead of same time with 10 mins warm up to avoid introducing environment errors. These patterns include both linear and curved paths spanning the full reachable workspace above the printing platform. They are designed to broadly cover common deposition scenarios and introduce sufficient variability in robot dynamics. During all deposition experiments, the deposition head maintains a fixed orientation perpendicular to the heated bed to reflect standard AM deposition conditions. The tool center point (TCP) moves at a constant linear speed of 10 mm/s to ensure consistent deposition performance across all patterns.

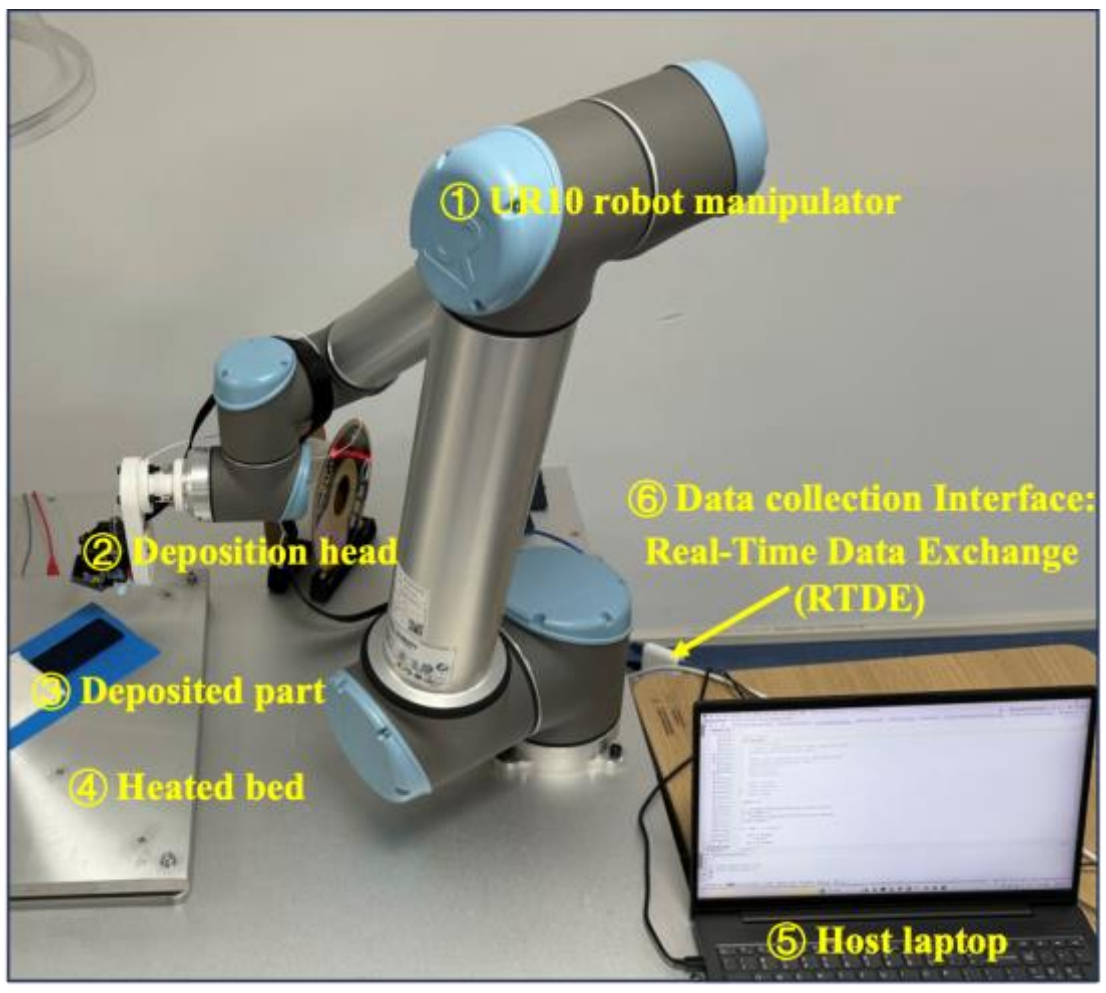

**Fig 5.** Physical setup and data collection

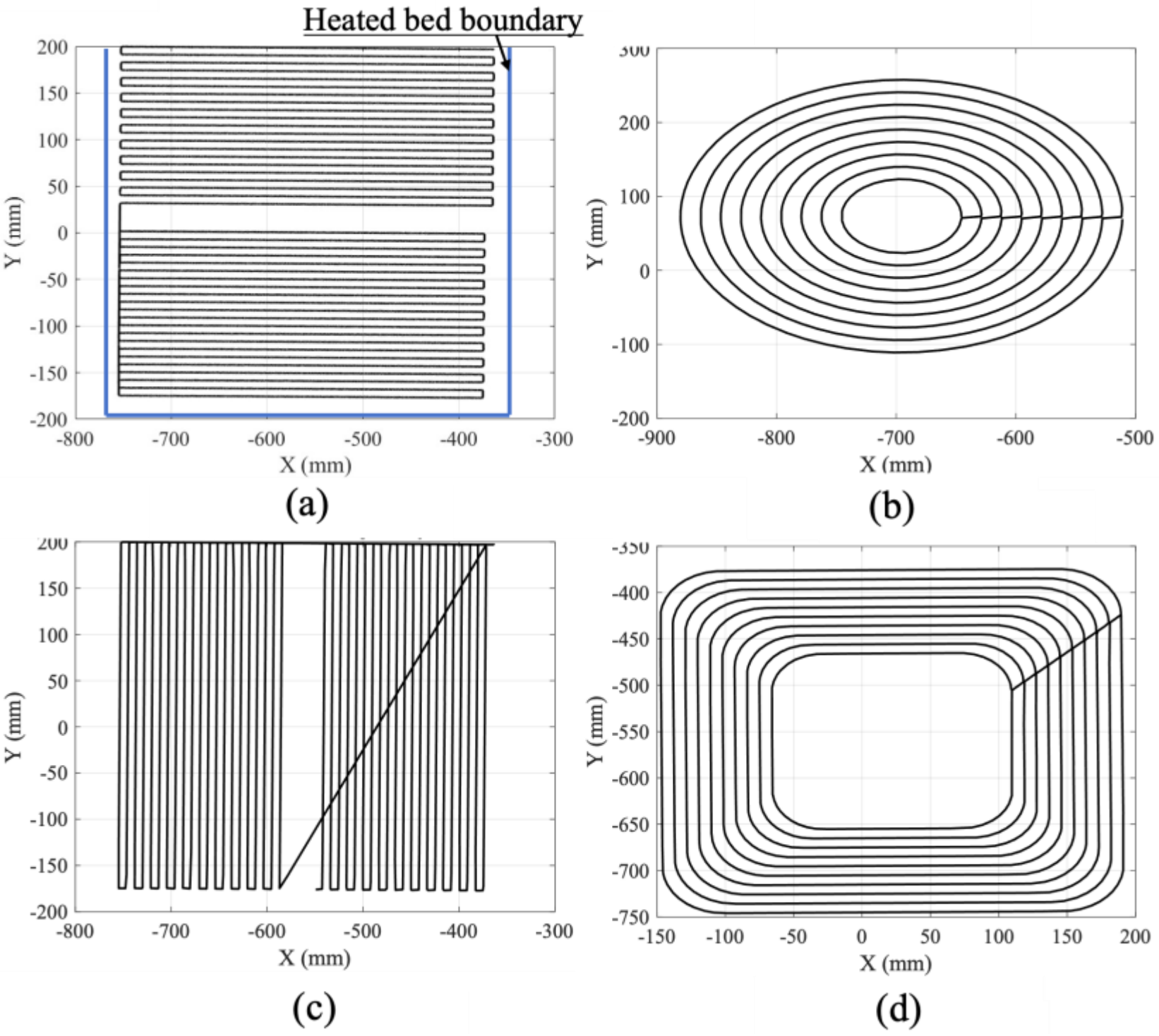

**Fig 6.** Training data set derived from four representative deposition patterns. (a) Horizontal scan-line deposition across heated bed width. (b) Circular contour deposition. (c) Vertical scan-line deposition across heated bed width. (d) Rectangular contour deposition.

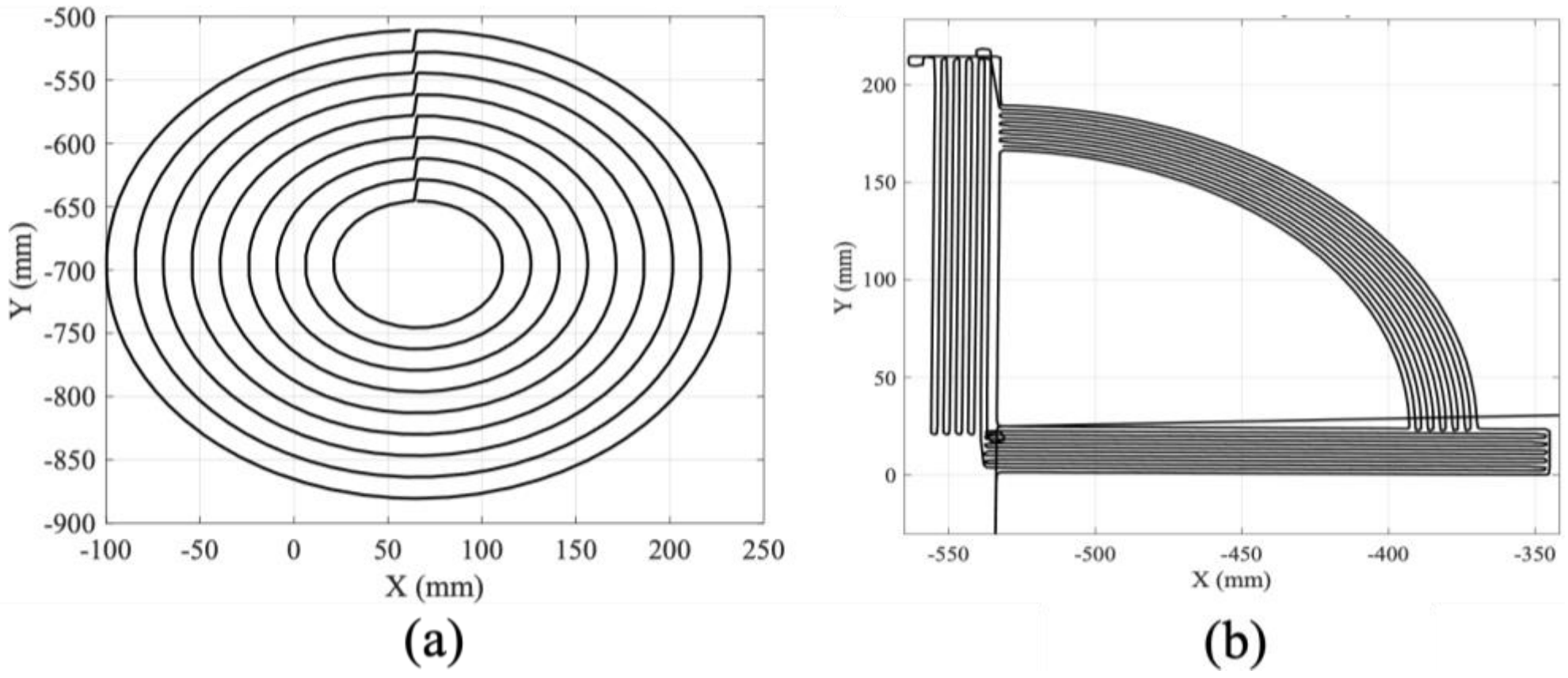

**Fig 7.** The test data set derived from two representative deposition patterns. (a) Circular contour deposition. (b) Rib-shaped part deposition.

## 3.2 Evaluation and comparison for proposed current prediction model

The kinematic characteristics of all six joints under different patterns were tested to evaluate the effectiveness of current compensation. **Fig 8** compares the joint angle $\boldsymbol{\theta}$ profiles for the designed excitation trajectory and the rib-shaped part deposition pattern. Under the excitation trajectory, all joints exhibited smooth and periodic motion with sufficient excitation (**Fig 8** (a)), whereas the printing pattern revealed more static and irregular dynamics. Specifically, as shown in **Fig 8**(b), joints 1, 2, 3, and 5 underwent sharp, short-cycle oscillations, while Joints 4 and 6 remained nearly static, only compensating for gravitational forces. This contrast illustrates the greater challenge posed by real printing scenarios for physics-based current prediction. Using the existing dynamics-based prediction method, we firstly evaluated the current prediction performance across two test patterns (**Fig 7**). The resulting for $\boldsymbol{i}_{pred}$ errors is summarized in **Table 1**. The best-case NRMSE reached 12.98% (RMSE: 0.41 A), while the worst exceeded 83.32% (RMSE: 5.12 A), indicating significant performance degradation when the model is applied to patterns with low joint activation and strong process constraints.

To improve prediction accuracy, we trained five joint-specific C-LSTM networks using four representative deposition patterns shown in **Fig 6**. The training inputs included ($\boldsymbol{\theta}$, $\dot{\boldsymbol{\theta}}$, $\ddot{\boldsymbol{\theta}}$ , along with corresponding physics-based current predictions (**Table 1**). Model configurations for residual compensation are summarized in **Table 2**. The $w$ was empirically set to 70 based on the typical current fluctuation cycles observed during deposition. Network hyperparameters, such as the number of LSTM units, dropout rates, training epochs, and batch size, were tuned through trial and error to ensure robust performance. For Joint 6, whose motion remains nearly static and contributes less than 4% to the total current, the current was approximated using the average value from the training data instead of training a dedicated C-LSTM model.

After training, the C-LSTM networks were validated using two unseen deposition patterns (**Fig 7**). The $\boldsymbol{i}_{pred}$ and $\boldsymbol{i}_{meas}$ for all six joints are shown in **Fig 9** and **Fig 10** for the circular contour and rib-shaped part patterns, respectively. Quantitative error results are presented in **Table 3**. Across all joints, the compensation method reduced the RMSE to as low as 0.21 A and the NRMSE to 3.93%, with the worst-case error still within 0.16 A and 15.5%.

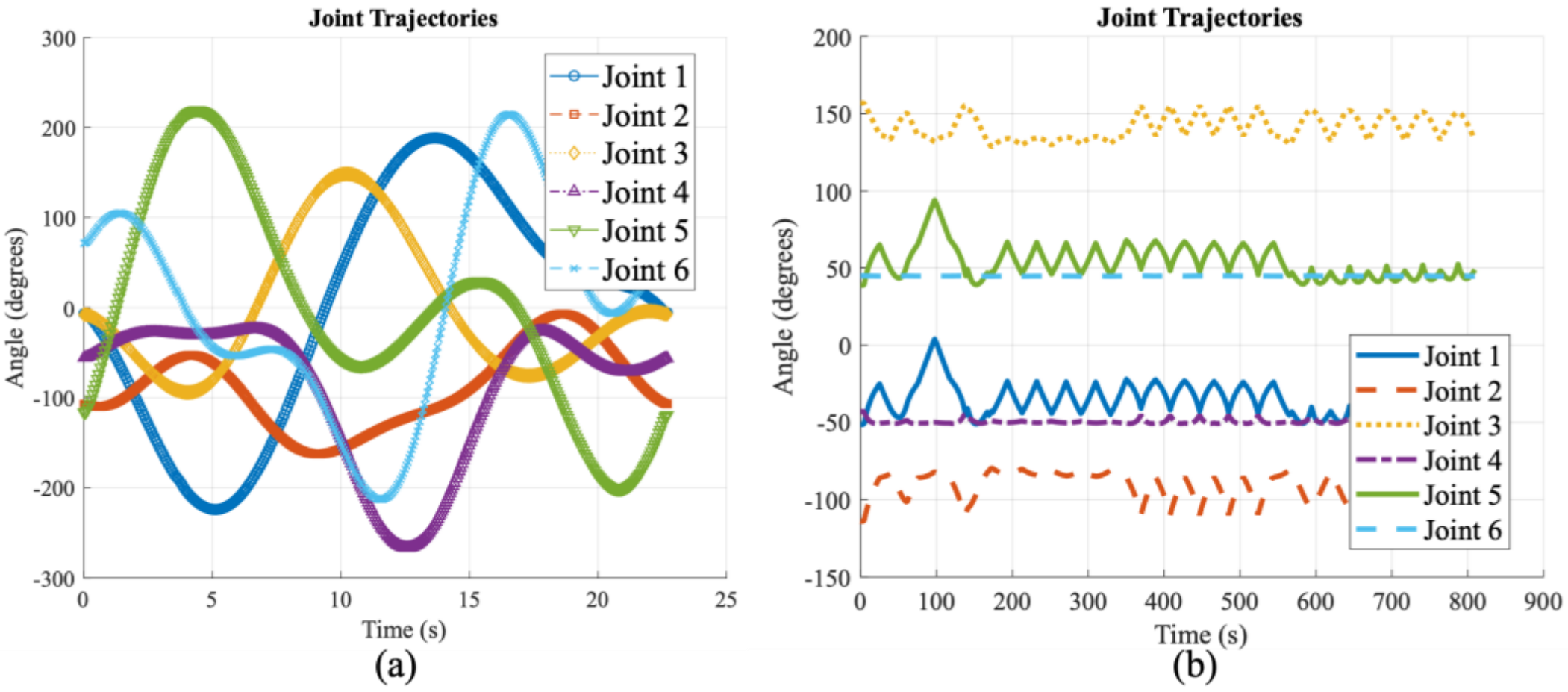

**Fig 8.** Joint angle profiles of UR10 all six joints under: (a) the designed excitation trajectory with sufficient joint excitation. (b) the rib-shaped part pattern deposition with realistic process constraints.

**Table 1.** Existing robot-dynamics-based model (Heredia et al., 2021) used for UR10 six joint $\boldsymbol{i}_{pred}$ with RMSE and NRMSE based on two deposition patterns in test dataset.

| Joint no. | Joint 1 | Joint 2 | Joint 3 | Joint 4 | Joint 5 | Joint 6 |
| --- | --- | --- | --- | --- | --- | --- |
| **Current prediction error for circular contour deposition** | | | | | | |
| RMSE (A) | 0.41 | 5.12 | 2.03 | 0.18 | 0.16 | 0.17 |
| NRMSE | 12.98% | 83.32% | 76.25% | 16.66% | 14.34% | 20.68% |
| **Current prediction error for rib-shaped part deposition** | | | | | | |
| RMSE (A) | 0.31 | 2.17 | 1.36 | 0.29 | 0.14 | 0.19 |
| NRMSE | 9.28% | 41.44% | 61.58% | 27.19% | 12.59% | 17.09% |

**Table 2.** C-LSTM networks architecture specifications for residual compensation model

| Parameter | C-LSTM (Compensation current) |
| --- | --- |
| Network Count | 5 (one per joint) |
| Input Window Size | 70 time sample points for a sequence |
| Input Features | ($\boldsymbol{\theta}$, $\dot{\boldsymbol{\theta}}$, $\ddot{\boldsymbol{\theta}}$) for each joint |
| LSTM Layers | 1 × 80 units |
| Dropout Rate | 0.2 |
| Optimizer | Adam ($lr$=0.001) |
| Regularization | Dropout |
| Training Epochs | 200 (max) |
| Batch Size | 32 |
| Loss Function | MSE |
| Train data | Data from four printing patterns in **Fig 6** |
| Test data | Data from two printing patterns in **Fig 7** |

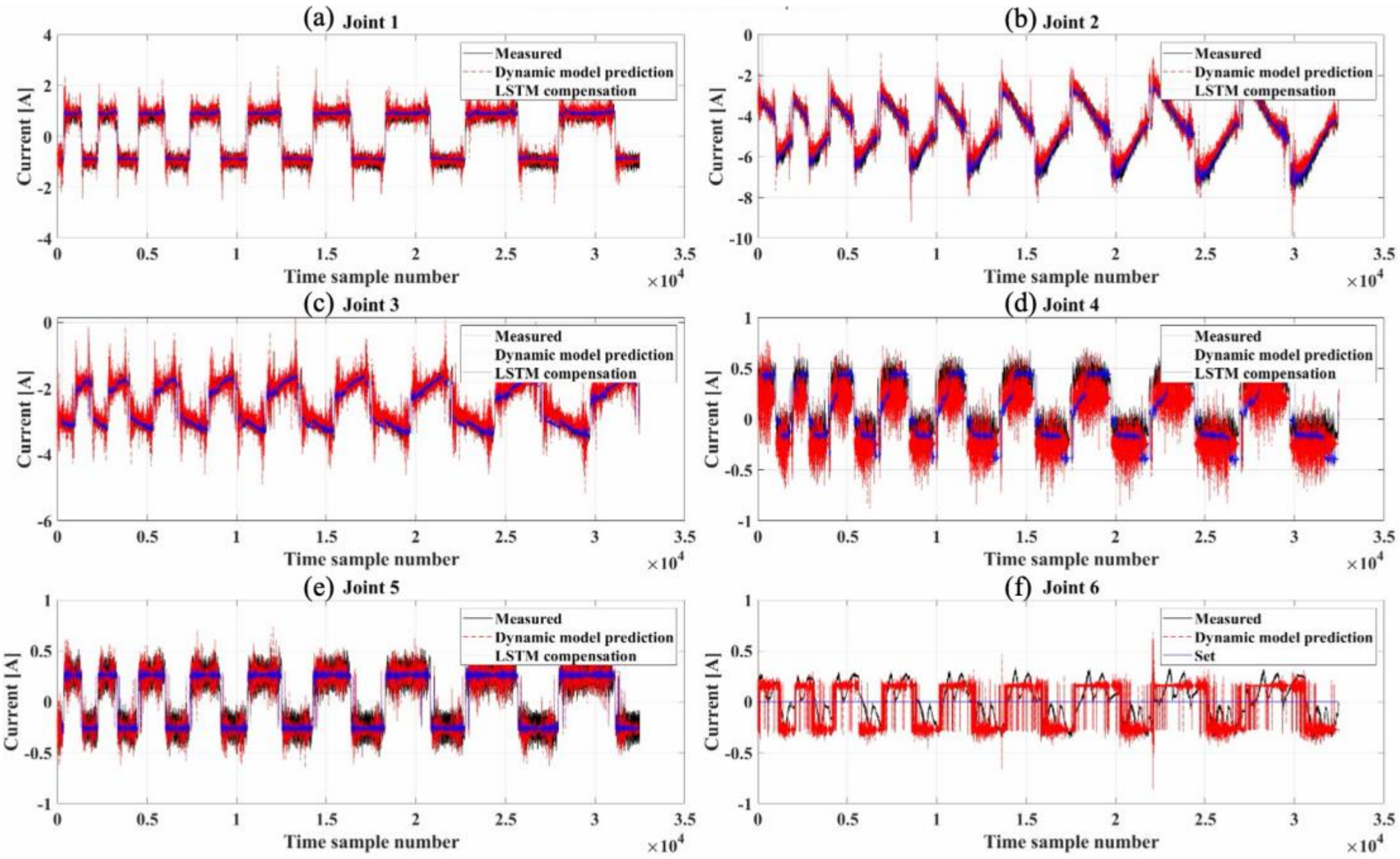

**Fig 9.** UR10 six joint $\boldsymbol{i}_{meas}$ and $\boldsymbol{i}_{pred}$ comparison based on circular contour deposition obtained from RTDE measured, existing robot-dynamics-based model, and compensation by C-LSTM networks. (a) Joint 1. (b) Joint 2. (c) Joint 3. (d) Joint 4. (e) Joint 5. (f) Joint 6.

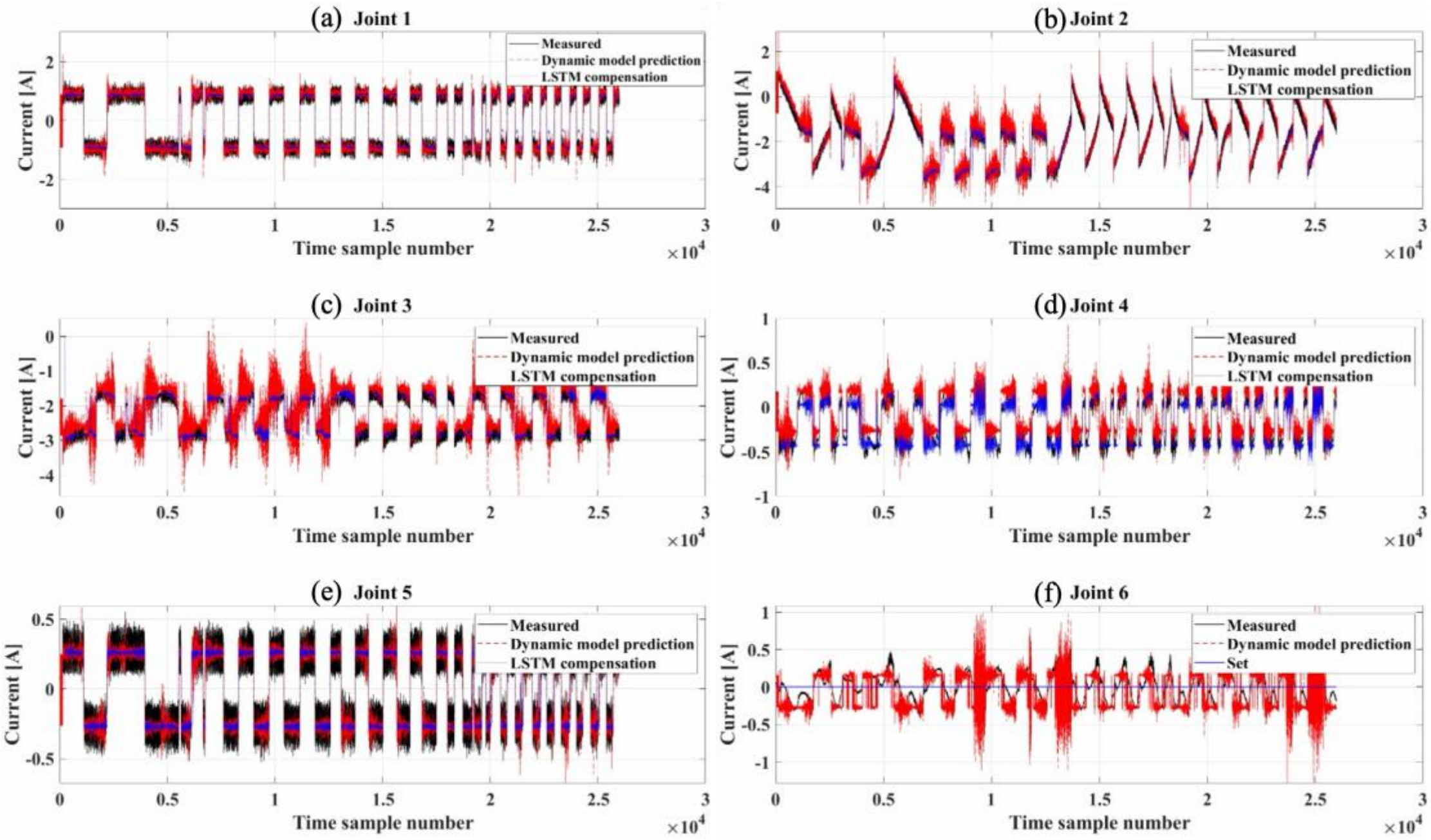

**Fig 10.** UR10 six joint $\boldsymbol{i}_{meas}$ and $\boldsymbol{i}_{pred}$ comparison based on rib-shaped part deposition obtained from RTDE measured, existing robot-dynamics-based model, and compensation by C-LSTM networks. (a) Joint 1. (b) Joint 2. (c) Joint 3. (d) Joint 4. (e) Joint 5. (f) Joint 6.

**Table 3.** UR10 six joint $\boldsymbol{i}_{pred}$ with RMSE and NRMSE using physics-informed LSTM model based on two deposition patterns in test dataset.

| Joint no. | Joint 1 | Joint 2 | Joint 3 | Joint 4 | Joint 5 |
| --- | --- | --- | --- | --- | --- |
| **Current prediction error for circular contour deposition** | | | | | |
| RMSE (A) | 0.23 | 0.39 | 0.32 | 0.16 | 0.10 |
| NRMSE | 7.32% | 6.61% | 12.01% | 15.50% | 9.24% |
| **Current prediction error for rib-shaped part deposition** | | | | | |
| RMSE (A) | 0.23 | 0.21 | 0.32 | 0.10 | 0.09 |
| NRMSE | 7.34% | 3.93% | 14.69% | 10.04% | 8.78% |

## 3.3 Evaluation and comparison for proposed EC LSTM

Building upon the $\boldsymbol{i}_{comp}$ from Section 3.2, this section evaluates the effectiveness of the proposed EC LSTM model for power prediction and EC estimation. A unified LSTM network was constructed to map the six-joint $\boldsymbol{i}_{comp}(s_t)$ sequences to the corresponding $\boldsymbol{P}_{pred}(s_t)$. The $\boldsymbol{P}_{pred}$ was then numerically integrated over time to obtain the estimated EC for each deposition pattern. The detailed network configuration for the power prediction model is summarized in **Table 4**. The LSTM network set $w' = 50$ consisting of $\boldsymbol{i}_{comp}$ from all six joints. The architecture includes two LSTM layers with 64 and 32 units respectively, followed by a dense regression output layer. Dropout regularization and L2 penalties were applied to prevent overfitting, and early stopping was used to terminate training once validation performance plateaued. The network was trained using the Adam optimizer with a 0.001 learning rate with decay strategy. The model was trained using the $\boldsymbol{i}_{comp}$ from four representative deposition patterns introduced in **Fig 6**, and its performance was evaluated on the two test patterns. The training loss convergence is shown in **Fig 11**. As shown in **Fig 12**, the proposed EC LSTM model outperforms the baseline linear regression model (Heredia et al., 2021) in both test cases. The EC LSTM network demonstrates significantly improved accuracy in capturing the temporal fluctuations and peak demands of robotic power consumption, particularly in regions of rapid current variation. Quantitative comparisons are presented in **Table 5**.

**Table 4.** Architecture specifications for the EC LSTM network

| Parameter | EC LSTM |
| --- | --- |
| Network Count | 1 (unified) |
| Input Window Size | 50 time sample points for a sequence |
| Input Features | 6 joint currents |
| LSTM Layers | 64×32 units |
| Dropout Rate | 0.1 |
| Optimizer | Adam ($lr$ =0.001, decaying /epoch) |
| Regularization | Dropout + L2 (0.01) |
| Training Epochs | 100 (max, early stopping) |
| Batch Size | 128 |
| Loss Function | MSE |
| Train data | 80% of the sequences (randomly selected from all four printing patterns shown in **Fig 6**) |
| Validate data | 20% of the sequences (randomly selected from all four printing patterns shown in **Fig 6**) |
| Test data | Data from two printing patterns in **Fig 7** |

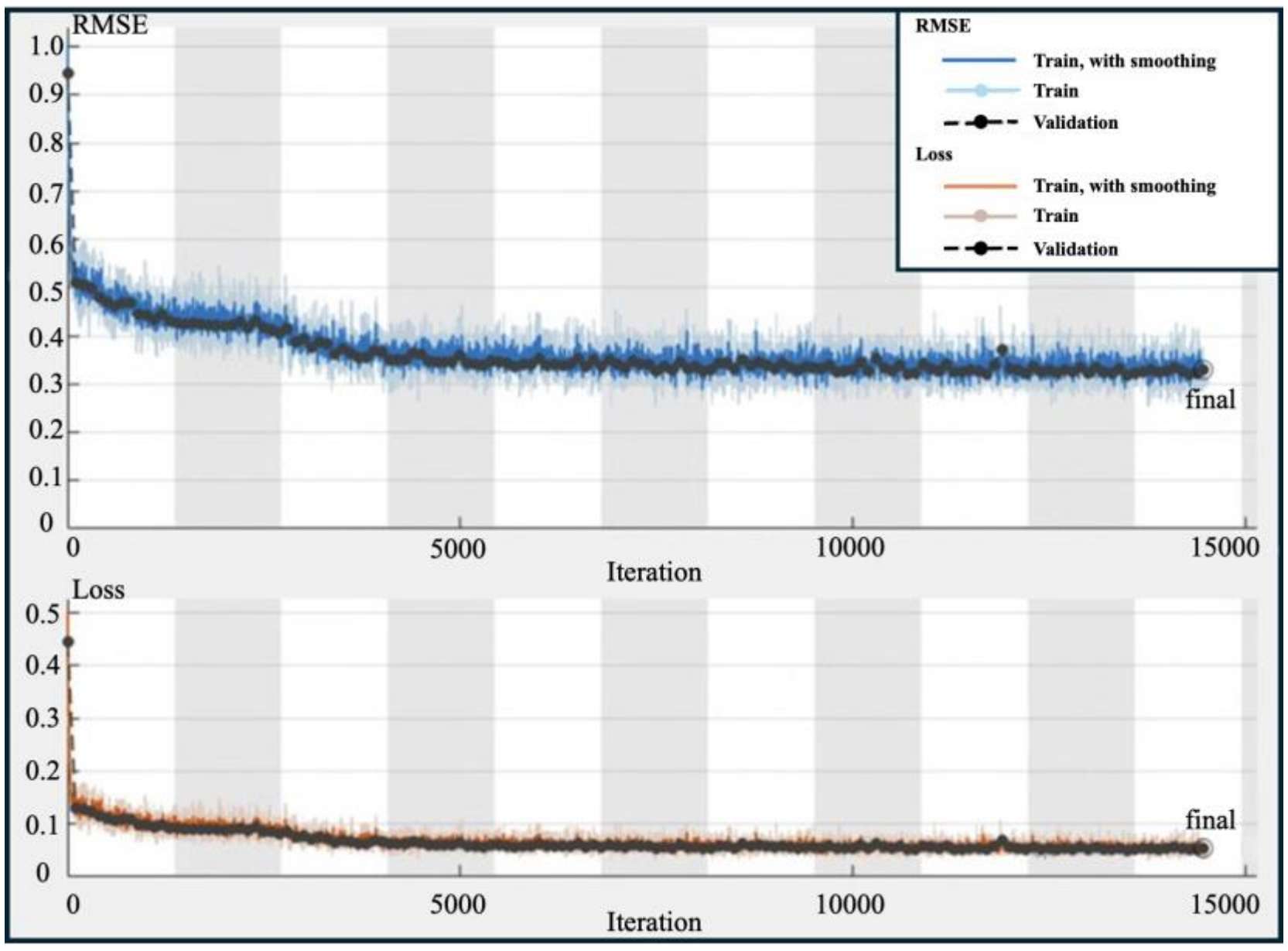

**Fig 11.** Training process for EC LSTM network.

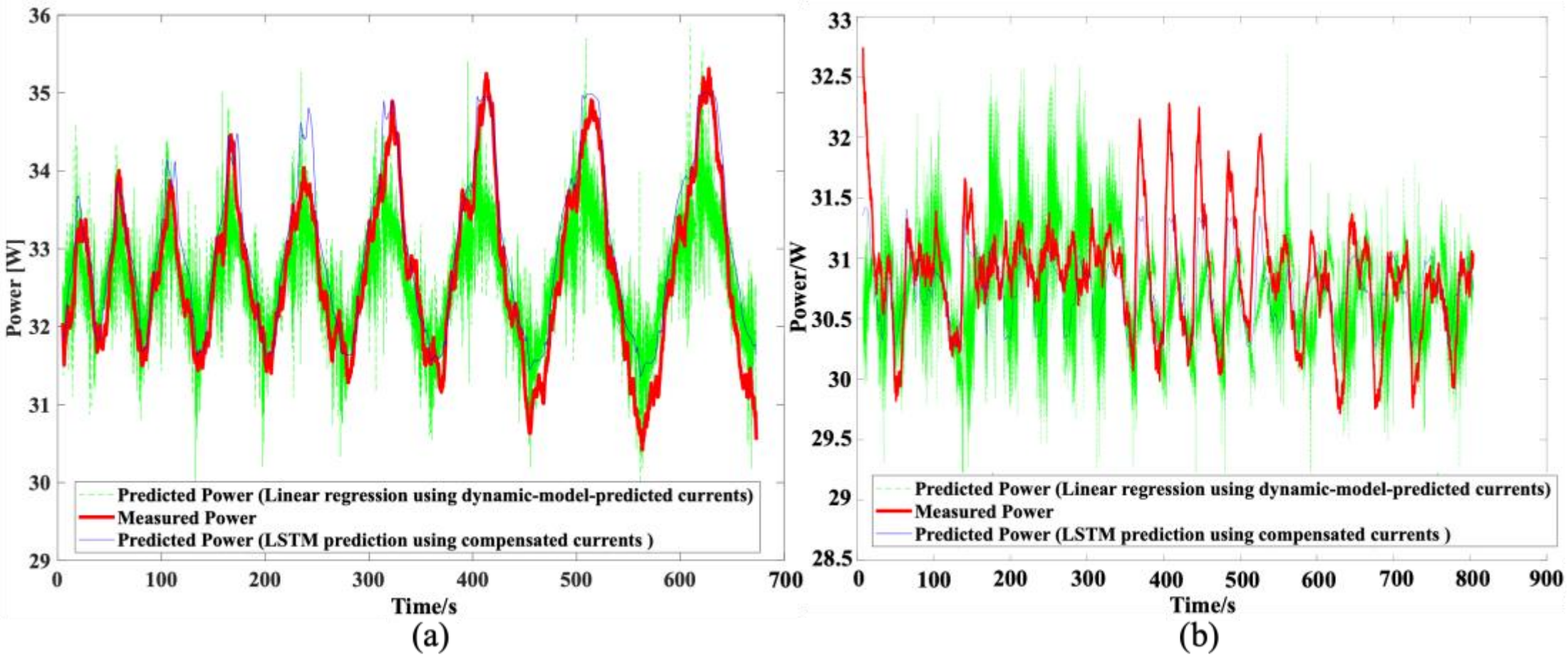

**Fig 12.** UR10 $\boldsymbol{P}_{pred}$ for test data using exiting method (linear regression) (Heredia et al., 2021) and developed EC LSTM network. (a) Circular contour deposition. (b) Rib-shaped part deposition.

**Table 5.** UR10 $\boldsymbol{P}_{pred}$ and EC prediction error with RMSE and NRMSE using testing dataset for existing linear regression model (Heredia et al., 2021) and developed EC LSTM network.

| Category | Existing method | Proposed method |
| --- | --- | --- |
| **Tra con-center circles** | | |
| Power RMSE | 3.97 w | 0.40 w |
| Power NRMSE % | 14.45% | 1.23% |
| Measured EC | 22066.18 J | |
| EC MAPE | 2150.29 J | 219.94 J |
| EC MAPE% | 9.78% | 1.01% |
| **Tra Rib** | | |
| Power RMSE | 2.97 w | 0.40 w |
| Power NRMSE | 10.80% | 1.13% |
| Measured EC | 24810.48 J | |
| EC MAPE | 1838.45 J | 213.74 J |
| EC MAPE% | 7.40% | 0.87% |

# 3.4 Results discussion

This section discusses the significance and effectiveness of the proposed physics-informed LSTM framework, based on the evaluation results of $\boldsymbol{i}_{pred}$ and $\boldsymbol{P}_{pred}$ prediction presented in Sections 3.2 and 3.3. First, an robot-dynamics-based model (Heredia et al., 2021) is used as $\boldsymbol{i}_{pred}$ baseline based on estimated dynamic parameters. As shown in **Table 1**, the $\boldsymbol{i}_{pred}$ errors increase substantially, with the worst-case NRMSE reaching 83.32% (RMSE: 5.12 A), and even the best case still yielding an NRMSE of 12.98% (RMSE: 0.41 A). While (Heredia et al., 2021) reported an NRMSE of around 10% using an excitation trajectory with full joint activation, the model's accuracy degrades considerably when applied to real AM deposition tasks. These AM patterns often require the robot manipulator to remain nearly static or exhibit only minimal activity(see **Fig 8** (b)). Under such quasi-static conditions, the effects of unmodeled dynamics such as static friction, load-dependent disturbances, and nonlinear joint behaviors become more evident.

Contrastively, we propose a physics-informed LSTM model using residual compensation C-LSTM model. As shown in **Table 3**, this compensation strategy significantly enhances prediction accuracy across all joints. For the deposition pattern in two test dataset, the best-case prediction error declined to NRMSE 3.93% (RMSE: 0.21 A), and the worst-case remained below 15.5% (RMSE: 0.16 A), confirming the effectiveness of the proposed method. **Fig 9** and **Fig 10** further demonstrate that the compensated current predictions show a much closer alignment with the $\boldsymbol{i}_{meas}$ compared to the pure dynamics model. Besides, unlike neural-network-based models that directly map joint states to currents (Raissi et al., 2019). By learning only the residuals of physics-based predictions, rather than the full mapping, the model effectively adapts to unseen deposition patterns across different tasks and time periods. The learned compensation can be physically interpreted as corrections for simplified dynamics (Karniadakis et al., 2021), such as friction approximations (e.g., sign functions) and unmodeled joint elasticity (Mamedov & Mikhel, 2020). This physics-informed structure ensures that the C-LSTM learns meaningful physical corrections rather than arbitrary data correlations, resulting in more robust performance when applied to novel AM patterns that deviate significantly from the training patterns (Willard et al., 2022).

Building upon the $\boldsymbol{i}_{comp}$, we further developed an EC LSTM network to predict instantaneous power and the entire EC. As shown in **Fig 12**, compared to conventional linear regression methods, our sequence-based EC LSTM model effectively captures the temporal dependencies and nonlinear characteristics of power variation. In contrast, linear regression methods exhibit significant prediction errors, particularly in peak and valley regions of the power profile. As demonstrated in **Table 5**, For the circular contour deposition pattern, the proposed model reduced the power prediction RMSE from 3.97 W to 0.40 W, and the NRMSE from 14.45% to 1.23%. Similarly, the absolute error in EC estimation was reduced from 2150.29 J (9.78%) to 219.94 J (1.01%). For the rib-shaped part deposition, the LSTM model achieved comparable improvements, reducing the EC error percentage from 7.18% to 0.87%. Importantly, these results were obtained on fully unseen test sets, collected on different days and involving deposition patterns that were not included in training. In contrast, existing neural-network-based model (Z. Wang, Li, et al., 2025) are often evaluated using a small portion (e.g., the last 10%) of the same deposition pattern data for testing, rather than truly unseen scenarios. This limits the assessment of their generalization ability. By comparison, the proposed hybrid framework achieves accurate and robust EC prediction on fully unseen trajectories collected on different days.

Furthermore, a standalone LSTM-only benchmark was not included for two reasons that are directly tied to these observations. The proposed hybrid model already inherits the full data-driven capability of a pure LSTM while being physically regularized by the robot physics model, making it functionally equivalent to an LSTM baseline but with stronger physical consistency. Furthermore, under the quasi-static and constrained motions typical of robot-assisted AM, a purely data-driven LSTM tends to overfit and produce physically inconsistent predictions, as widely reported in prior studies (R. Zhang et al., 2020).

Importantly, our work is among the first to focus specifically on EC modeling in robot-assisted AM. Existing EC modeling approaches typically use either task-agnostic excitation trajectories or point-to-point movements, which do not reflect the unique constraints of AM deposition, such as continuous path following, fixed nozzle orientation, and gravity-dominated quasi-static motion. These factors introduce unmodeled disturbances and nonlinearities that limit the effectiveness of purely physics-based or data-driven approaches. By formulating a two-stage physics-informed LSTM modeling framework tailored to AM-specific motion patterns, our method overcomes these limitations and enables accurate, generalizable EC prediction for real-world robotic deposition tasks. Moreover, this capability is enabled by model’s robot physics–based joint current prediction, allowing the robot EC estimation to be further refined through data-driven compensation. As a result, it supports pre-execution EC estimation for any given AM deposition pattern, providing a reliable basis for future energy-efficient motion planning and optimization.

# 4. Conclusion and Future Work

This paper presented a physics-informed LSTM modeling framework for EC prediction in robot-assisted AM, effectively addressing the limitations of purely physics-based or neural-network-based approaches under AM-specific motion constraints. Specifically, the framework firstly derived joint-level motor current from robotic physics modeling and then refined it via C-LSTM networks trained to capture residual errors induced by quasi-static, constrained deposition motions. An EC LSTM model subsequently mapped the compensated current sequences to instantaneous power and total EC, enabling reliable EC estimation for arbitrary deposition patterns. The proposed method was validated through physical experiments on six representative printing patterns using a UR10 robot. Results show that the framework significantly improves prediction accuracy and generalization, reducing the EC estimation error from 9.78% to 1.01% on unseen trajectories. Notably, the ability to estimate EC prior to execution establishes a critical foundation for energy-aware planning in robot-assisted AM.

The future work will develop an EC-guided motion planning model for robot manipulator, to generate motion plans that minimize EC for a given deposition pattern. This will enable energy-efficient and intelligent process planning in robot-assisted AM, contributing to the broader vision of sustainable manufacturing.

# CRediT Authorship Contribution Statement

**C. L. Li**: Review, Methodology, Validation, Formal analysis, Writing original draft. **Y. C. Jiao**: Data curation, Validation, Formal analysis. **K. Ren**: Supervision, Writing – Review & Editing. **N. Liu**: Supervision, Writing – Review & Editing. and **Y. F. Zhang**: Supervision, Methodology, Conceptualization.

# Declaration of Competing Interest

The authors declare that they have no known competing financial interests or personal relationships that could have appeared to influence the work reported in this paper.

# Generative AI Usage Statement

The authors confirm that no AI-generated content, data analysis, or conceptual contributions were incorporated into this manuscript.

# Acknowledgment

This work was supported in part by the following grants: National Natural Science Foundation of China under grant 52305558, The Key Research and Development Plan of Zhejiang Province 2023C01169, the Fundamental Research Funds for the Central Universities 226-2024-00013.

# References

Aduba, J. Jr., Asgari, B., Ennajih, Y., & Shimada, K. (2025). Impact of learning on energy consumption and energy efficiency: Empirical evidence from manufacturing industry. *Journal of Cleaner Production*, *492*, 144843. https://doi.org/10.1016/j.jclepro.2025.144843

Bekker, A., Verlinden, J., & Galimberti, G. (2016). *CHALLENGES IN ASSESSING THE SUSTAINABILITY OF WIRE + ARC ADDITIVE MANUFACTURING FOR LARGE STRUCTURES*.

*Executive summary – Electricity 2025 – Analysis*. (n.d.). IEA. Retrieved October 16, 2025, from https://www.iea.org/reports/electricity-2025/executive-summary

Featherstone, R. (1983). The Calculation of Robot Dynamics Using Articulated-Body Inertias. *The International Journal of Robotics Research*, *2*(1), 13–30. https://doi.org/10.1177/027836498300200102

Gadaleta, M., Pellicciari, M., & Berselli, G. (2019). Optimization of the energy consumption of industrial robots for automatic code generation. *Robotics and Computer-Integrated Manufacturing*, *57*, 452–464. https://doi.org/10.1016/j.rcim.2018.12.020

Gautier, M., & Briot, S. (2013). Dynamic parameter identification of a 6 DOF industrial robot using power model. *2013 IEEE International Conference on Robotics and Automation*, 2914–2920. https://doi.org/10.1109/ICRA.2013.6630981

Gautier, M., & Khalil, W. (1990). Direct calculation of minimum set of inertial parameters of serial robots. *IEEE Transactions on Robotics and Automation*, *6*(3), 368–373. https://doi.org/10.1109/70.56655

Gonçalves, A., Ferreira, B., Leite, M., & Ribeiro, I. (2023). Environmental and Economic Sustainability Impacts of Metal Additive Manufacturing: A Study in the Industrial Machinery and Aeronautical Sectors. *Sustainable Production and Consumption*, *42*, 292–308. https://doi.org/10.1016/j.spc.2023.10.004

Heredia, J., Schlette, C., & Kjærgaard, M. B. (2021). Data-Driven Energy Estimation of Individual Instructions in User-Defined Robot Programs for Collaborative Robots. *IEEE Robotics and Automation Letters*, *6*(4), Article 4. https://doi.org/10.1109/LRA.2021.3094781

Hollerbach, J. M. (1980). *A Recursive Lagrangian Formulation of Manipulator Dynamics*. https://dspace.mit.edu/handle/1721.1/6317

Jiang, P., Wang, Z., Li, X., Wang, X. V., Yang, B., & Zheng, J. (2023). Energy consumption prediction and optimization of industrial robots based on LSTM. *Journal of Manufacturing Systems*, *70*, 137–148. https://doi.org/10.1016/j.jmsy.2023.07.009

Karniadakis, G. E., Kevrekidis, I. G., Lu, L., Perdikaris, P., Wang, S., & Yang, L. (2021). Physics-informed machine learning. *Nature Reviews Physics*, *3*(6), 422–440. https://doi.org/10.1038/s42254-021-00314-5

Kasilingam, S., Yang ,Ruoyu, Singh ,Shubhendu Kumar, Farahani ,Mojtaba A., Rai ,Rahul, & and Wuest, T. (2024). Physics-based and data-driven hybrid modeling in manufacturing: A review. *Production & Manufacturing Research*, *12*(1), 2305358. https://doi.org/10.1080/21693277.2024.2305358

Kolíbal, Z., & Smetanová, A. (2010). Experimental implementation of energy optimization by robot movement. *19th International Workshop on Robotics in Alpe-Adria-Danube Region (RAAD 2010)*, 333–339. https://doi.org/10.1109/RAAD.2010.5524564

Li, C., Ren, K., Liu, N., & Zhang, Y. F. (2024). *A Novel Pivot-Move Strategy for Dual-Robot Manipulator Additive Manufacturing: Enabling Collision Avoidance Without Halting Deposition* (SSRN Scholarly Paper No. 5017746). Social Science Research Network. https://doi.org/10.2139/ssrn.5017746

Li, C., Wu, B., Zhang, Z., & Zhang, Y. (2023). A novel process planning method of 3 + 2-axis additive manufacturing for aero-engine blade based on machine learning. *Journal of Intelligent Manufacturing*, *34*(4), 2027–2042. https://doi.org/10.1007/s10845-021-01898-6

Li, P., Liang, J., Xue, Y., & Tan, S. (2025). Optimization of agricultural biomass Supply: Dual reduction of cost and carbon emissions based on multi-objective arithmetic optimization algorithm. *Journal of Cleaner Production*, *511*, 145670. https://doi.org/10.1016/j.jclepro.2025.145670

Lin, H.-I., Mandal, R., & Wibowo, F. S. (2024). BN-LSTM-based energy consumption modeling approach for an industrial robot manipulator. *Robotics and Computer-Integrated Manufacturing*, *85*, 102629. https://doi.org/10.1016/j.rcim.2023.102629

Luh, J. Y. S., Walker, M. W., & Paul, R. P. C. (1980). On-Line Computational Scheme for Mechanical Manipulators. *Journal of Dynamic Systems, Measurement, and Control*, *102*(2), 69–76. https://doi.org/10.1115/1.3149599

Ma, Z., Gao, M., Wang, Q., Wang, N., Li, L., Liu, C., & Liu, Z. (2021). Energy consumption distribution and optimization of additive manufacturing. *The International Journal of Advanced Manufacturing Technology*, *116*(11), 3377–3390. https://doi.org/10.1007/s00170-021-07653-8

Mamedov, S., & Mikhel, S. (2020). Practical Aspects of Model-Based Collision Detection. *Frontiers in Robotics and AI*, *7*, 571574. https://doi.org/10.3389/frobt.2020.571574

Perani, M., Jandl, R., Baraldo, S., Valente, A., & Paoli, B. (2023). Long-short term memory networks for modeling track geometry in laser metal deposition. *Frontiers in Artificial Intelligence*, *6*. https://doi.org/10.3389/frai.2023.1156630

Raileanu, S., Anton, F., Iatan, A., Borangiu, T., Anton, S., & Morariu, O. (2017). Resource scheduling based on energy consumption for sustainable manufacturing. *Journal of Intelligent Manufacturing*, *28*(7), 1519–1530. https://doi.org/10.1007/s10845-015-1142-5

Raissi, M., Perdikaris, P., & Karniadakis, G. E. (2019). Physics-informed neural networks: A deep learning framework for solving forward and inverse problems involving nonlinear partial differential equations. *Journal of Computational Physics*, *378*, 686–707. https://doi.org/10.1016/j.jcp.2018.10.045

*Real-Time Data Exchange (RTDE) Guide—22229*. (n.d.). Retrieved July 30, 2025, from https://www.universal-robots.com/articles/ur/interface-communication/real-time-data-exchange-rtde-guide/

*Real-Time Data Exchange (RTDE) Guide—PolyScope Tutorials documentation*. (n.d.). Retrieved November 1, 2025, from https://docs.universal-robots.com/tutorials/communication-protocol-tutorials/rtde-guide.html

Robot Modeling and Control, Second Edition [Bookshelf]. (2022). *IEEE Control Systems*, *42*(1), 126–128. https://doi.org/10.1109/MCS.2021.3122271

Saunders, S. (2019, November 19). Generative Design, Digital Twin, WAAM 3D Printing Used to Optimize Industrial Robot Arm. *3DPrint.Com | The Voice of 3D Printing / Additive Manufacturing*. https://3dprint.com/260038/generative-design-digital-twin-waam-3d-printing-used-to-optimize-industrial-robot-arm/

Sciavicco, L., & Siciliano, B. (2012). *Modelling and Control of Robot Manipulators*. Springer Science & Business Media.

Swevers, J., Verdonck, W., & De Schutter, J. (2007). Dynamic Model Identification for Industrial Robots. *IEEE Control Systems Magazine*, *27*(5), 58–71. https://doi.org/10.1109/MCS.2007.904659

Torayev, A., Martínez-Arellano, G., Chaplin, J. C., Sanderson, D., & Ratchev, S. (2024). Online and Modular Energy Consumption Optimization of Industrial Robots. *IEEE Transactions on Industrial Informatics*, *20*(2), 1198–1207. https://doi.org/10.1109/TII.2023.3272692

Verstraten, T., Furnémont, R., Mathijssen, G., Vanderborght, B., & Lefeber, D. (2016). Energy Consumption of Geared DC Motors in Dynamic Applications: Comparing Modeling Approaches. *IEEE Robotics and Automation Letters*, *1*(1), 524–530. https://doi.org/10.1109/LRA.2016.2517820

Wang, K., Yu, L., Xu, J., Zhang, S., & Qin, J. (2022). Energy consumption intelligent modeling and prediction for additive manufacturing via multisource fusion and inter-layer consistency. *Computers & Industrial Engineering*, *173*, 108720. https://doi.org/10.1016/j.cie.2022.108720

Wang, S., Wu, J., Zheng, R., & Tao, Y. (2024). Dynamic Parameters Identification for 6-DoF Industrial Robots. *2024 IEEE International Conference on Mechatronics and Automation (ICMA)*, 1171–1175. https://doi.org/10.1109/ICMA61710.2024.10633107

Wang, Z., Jiang, P., Li, X., He, Y., Wang, X. V., & Yang, X. (2025). A novel hybrid LSTM and masked multi-head attention based network for energy consumption prediction of industrial robots. *Applied Energy*, *383*, 125223. https://doi.org/10.1016/j.apenergy.2024.125223

Wang, Z., Li, X., Jiang, P., Wang, X. V., & Yuan, H. (2025). Energy consumption modeling based on operation mechanisms of industrial robots. *Robotics and Computer-Integrated Manufacturing*, *94*, 102971. https://doi.org/10.1016/j.rcim.2025.102971

Wensing, P. M., Wang, A., Seok, S., Otten, D., Lang, J., & Kim, S. (2017). Proprioceptive Actuator Design in the MIT Cheetah: Impact Mitigation and High-Bandwidth Physical Interaction for Dynamic Legged Robots. *IEEE Transactions on Robotics*, *33*(3), 509–522. https://doi.org/10.1109/TRO.2016.2640183

Willard, J., Jia, X., Xu, S., Steinbach, M., & Kumar, V. (2022). Integrating Scientific Knowledge with Machine Learning for Engineering and Environmental Systems. *ACM Comput. Surv.*, *55*(4), 66:1-66:37. https://doi.org/10.1145/3514228

Wu, J., Wang, J., & You, Z. (2010). An overview of dynamic parameter identification of robots. *Robotics and Computer-Integrated Manufacturing*, *26*(5), 414–419. https://doi.org/10.1016/j.rcim.2010.03.013

Yang, X., Du, Y., Li, L., Zhou, Z., & Zhang, X. (2023). Physics-Informed Neural Network for Model Prediction and Dynamics Parameter Identification of Collaborative Robot Joints. *IEEE Robotics and Automation Letters*, *8*(12), 8462–8469. https://doi.org/10.1109/LRA.2023.3329620

Yao, M., Zhao, Q., Shao, Z., & Zhao, Y. (2022). Research on power modeling of the industrial robot based on ResNet. *2022 7th International Conference on Automation, Control and Robotics Engineering (CACRE)*, 87–92. https://doi.org/10.1109/CACRE54574.2022.9834200

Yao, M., Zhou, X., Shao, Z., & Wang, L. (2024). A general energy modeling network for serial industrial robots integrating physical mechanism priors. *Robotics and Computer-Integrated Manufacturing*, *89*, 102761. https://doi.org/10.1016/j.rcim.2024.102761

Zhang, R., Liu, Y., & Sun, H. (2020). Physics-informed multi-LSTM networks for metamodeling of nonlinear structures. *Computer Methods in Applied Mechanics and Engineering*, *369*, 113226. https://doi.org/10.1016/j.cma.2020.113226

Zhang, T., Chen, Y., Ge, P., & Zou, Y. (2023). LSTM-based external torque prediction for 6-DOF robot collision detection. *Journal of Mechanical Science and Technology*, *37*(9), 4847–4855. https://doi.org/10.1007/s12206-023-0837-3

Zhang, W., Lu, Y.-H., & Hu, J. (2009). Optimal solutions to a class of power management problems in mobile robots. *Automatica*, *45*(4), 989–996. https://doi.org/10.1016/j.automatica.2008.11.004

# Appendix A: Identified $\boldsymbol{K}$ and $\boldsymbol{\pi}$

| **Joint no.** | $\boldsymbol{I_{XX}}$ $\mathrm{kg \cdot m^2}$ | $\boldsymbol{I_{XY}}$ $\mathrm{kg \cdot m^2}$ | $\boldsymbol{I_{XZ}}$ $\mathrm{kg \cdot m^2}$ | $\boldsymbol{I_{YY}}$ $\mathrm{kg \cdot m^2}$ | $\boldsymbol{I_{YZ}}$ $\mathrm{kg \cdot m^2}$ | $\boldsymbol{I_{ZZ}}$ $\mathrm{kg \cdot m^2}$ | $\boldsymbol{H_X}$ $\mathrm{kg \cdot m}$ | $\boldsymbol{H_Y}$ $\mathrm{kg \cdot m}$ | $\boldsymbol{H_Z}$ $\mathrm{kg \cdot m}$ | $\boldsymbol{m}$ $\mathrm{m}$ |
| --- | --- | --- | --- | --- | --- | --- | --- | --- | --- | --- |
| 1 | 30.510 | 0.000 | 0.000 | 30.515 | 0.000 | 0.000 | 0.000 | 0.000 | 0.000 | 4.035 |
| 2 | 1.351 | -1.048 | -0.500 | 1.856 | -0.146 | 2.770 | 0.119 | -2.462 | 0.996 | 13.970 |
| 3 | 0.573 | -0.082 | -0.004 | 0.645 | -0.205 | 0.324 | -0.089 | 0.618 | 1.441 | 4.697 |
| 4 | 0.144 | 0.005 | 0.001 | 0.023 | -0.039 | 0.143 | -0.193 | 0.383 | 0.114 | 1.110 |
| 5 | 0.009 | 0.001 | 0.001 | 0.007 | -0.004 | 0.002 | -0.009 | 0.034 | 0.058 | 0.518 |
| 6 | 0.018 | 0.021 | -0.008 | 0.047 | 0.001 | 0.056 | -0.031 | 0.054 | 0.027 | 0.402 |

| **Joint no.** | $\boldsymbol{K}$ $\mathrm{N \cdot m \cdot A^{-1}}$ | $\boldsymbol{J}$ $\mathrm{kg \cdot m}$ | $\boldsymbol{f_v}$ $\mathrm{N \cdot s}$ | $\boldsymbol{f_c}$ $\mathrm{N \cdot m}$ | $\boldsymbol{f_0}$ $\mathrm{N \cdot m}$ |
| --- | --- | --- | --- | --- | --- |
| 1 | 10.000 | 0.000 | 26.702 | 9.902 | -0.283 |
| 2 | 9.249 | 1.239 | 16.425 | 8.803 | -0.181 |
| 3 | 7.900 | 0.000 | 8.188 | 4.242 | -0.829 |
| 4 | 7.922 | 0.870 | 6.950 | 1.707 | -0.156 |
| 5 | 4.894 | 0.000 | 2.762 | 1.359 | -0.016 |
| 6 | 7.128 | 0.000 | 4.189 | 1.590 | -0.093 |

# Appendix B: Robot controller main outputs based on RTDE

| **Name** | **Type** | **Comment** |
| --- | --- | --- |
| Timestamp ($s_t$) | IEEE 754 floating point | Time elapsed since the controller was started [s] |
| actual_q ($\boldsymbol{\theta}(s_t)$) | 6×1 vector | Actual joint positions |
| actual_qd ($\dot{\boldsymbol{\theta}}(s_t)$) | 6×1 vector | Actual joint velocities |
| actual_current ($\boldsymbol{i}_{meas}(s_t)$) | 6×1 vector | Actual joint currents |
| actual_robot_voltage ($V_m(s_t)$) | IEEE 754 floating point | Safety Control Board: Robot voltage (48V) |
| actual_robot_current ($i_m(s_t)$) | IEEE 754 floating point | Safety Control Board: Robot current |
| ⋮ | ⋮ | ⋮ |